\documentclass[sigconf,nonacm]{acmart}
\AtBeginDocument{%
  }

\usepackage{tcolorbox}
\usepackage{subcaption}

\begin{document}

\title{GATOR: What Makes Conversations Successful in~Collaborative~Navigation?}

\author{Kourosh T. Baghaei}
\email{kteimour@gmu.edu}
\affiliation{%
  \institution{George Mason University}
  \city{Fairfax}
  \state{VA}
  \country{USA}
}

\author{Dieter Pfoser}
\email{dpfoser@gmu.edu}
\affiliation{%
  \institution{George Mason University}
  \city{Fairfax}
  \state{VA}
  \country{USA}
}

\author{Antonis Anastasopoulos}
\email{antonis@gmu.edu}
\affiliation{%
  \institution{George Mason University}
  \city{Fairfax}
  \state{VA}
  \country{USA}
}

\renewcommand{\shortauthors}{Baghaei et al.}

\begin{abstract}
When people navigate together, they acquire knowledge from the environment and communicate through language to build a shared mental model of it. How they do so when neither knows where the other is remains understudied, particularly outdoors. To study this setting, we developed GATOR (Guide and Tourist Outdoor Race), a 2-player game set in a virtual, street-level environment of Manhattan. A guide, who can see the route, must lead a tourist, who cannot, to a destination within 8 minutes, communicating only through text chat. We collected 475 rounds of the game from 154 participants in two phases. In the first phase (400 rounds), we annotated the chat messages by type and used logistic regression and SHAP values to relate conversation features to how quickly, if at all, the players succeeded. Features from the first 90 seconds of a game already predict its outcome better than a naive baseline. Faster games are associated with more references to landmarks, longer messages, and tourists who acknowledge the guide's instructions. Combining these results with a qualitative analysis, we identify three key components of successful conversations: descriptive language, asking for clarification before taking action, and active participation, such as responding promptly. In the second phase (75 rounds), we instructed players to follow these strategies, and the success rate was 78\%, compared to 66\% in the first phase. Our findings can inform the design of AI agents that navigate collaboratively with people, as well as future data collection for vision and language navigation.
\end{abstract}


\maketitle

\section{Introduction}

\begin{figure*}[t]
  \centering
  \includegraphics[width=\linewidth]{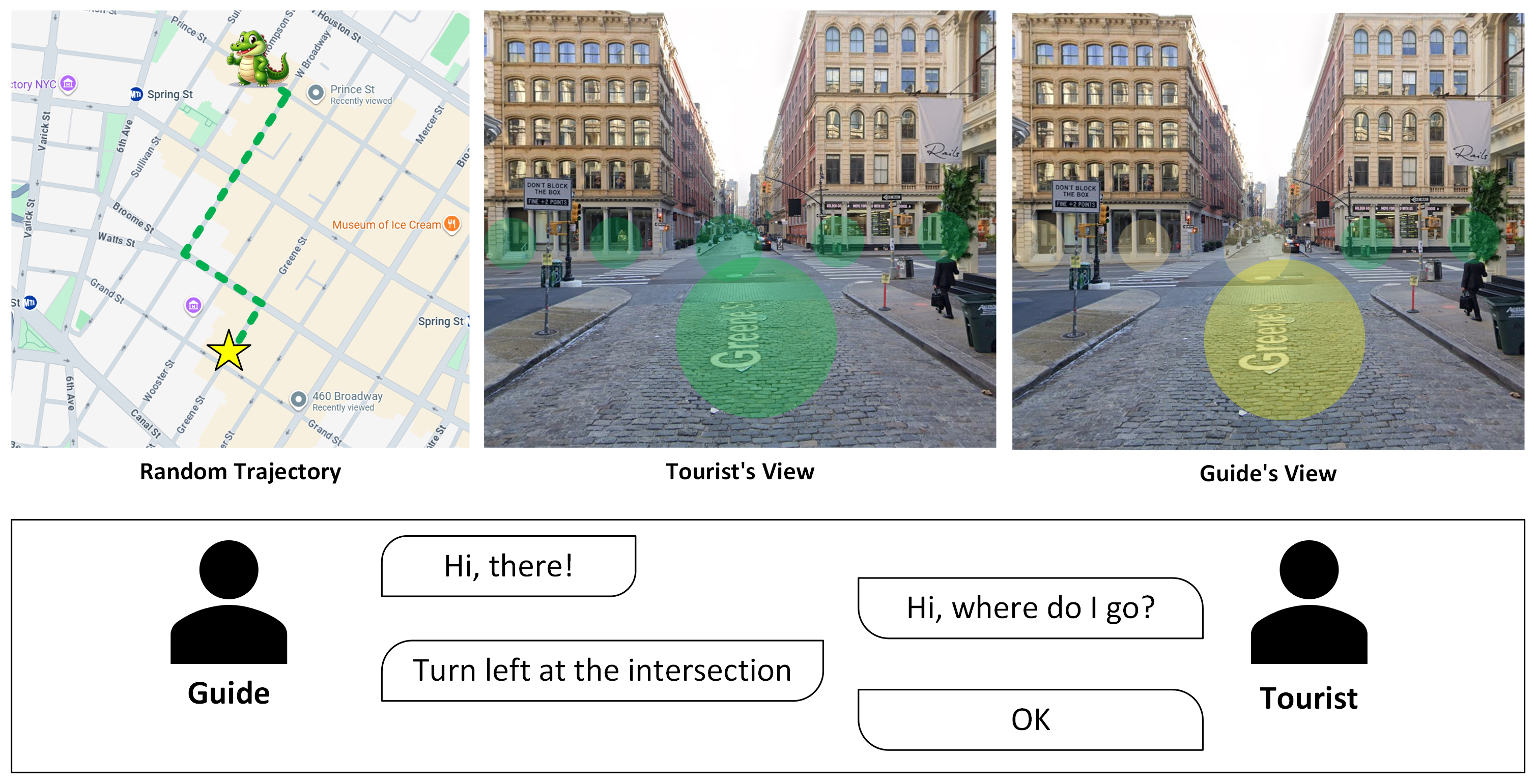}
  \caption{An overview of our 2-player game, GATOR. The guide and the tourist are assigned a random trajectory. Their common goal is to ensure that the tourist reaches the destination, marked by a 3D model of an alligator, within a limited time. Both players can move around by clicking on spheres. The guide can see the ground truth route as golden breadcrumbs. The players communicate through a chat window.}
  \Description{Four panels. Top left, labeled Random Trajectory: a street map with a dashed green route from a yellow star at the start, through two turns, to a cartoon alligator at the destination. Top center, labeled Tourist's View: a street-level view of an intersection with only green spheres on the road, marking the positions a player can move to. Top right, labeled Guide's View: the same view, but with some of the spheres in yellow, marking a route that leads ahead and to the left. Bottom: a chat between the guide and the tourist. The guide says: Hi, there! The tourist replies: Hi, where do I go? The guide says: Turn left at the intersection. The tourist replies: OK.}
  \label{fig:fig1}
\end{figure*}

Navigation is rarely an individual task in real-world scenarios \cite{Ishikawa_2023_nav_in_colab}. Drivers and passengers coordinate turns \cite{Antrobus_Burnett_Krehl_2017_driver_passenger_collab}, and groups of first responders must coordinate their efforts in unknown urban areas where roads and buildings are partially damaged and conventional maps and GPS systems are of little help \cite{Montello_Curtin_Bae_Mitchell_2023_collab_nav_overview_help_from_friends}.

This process, referred to as \textbf{collaborative navigation} in the literature \cite{Dalton_Hölscher_Montello_2019_wayfinding_social_activity}, is inherently a social activity. It requires group decision making and efficient communication of knowledge to construct a shared mental model of the environment.

The importance of landmarks and the ways in which different people select and describe them are well studied \cite{Zhou_Weibel_Fu_Winter_Huang_2021_indoor_landmarks,Quesnot_Roche_2015_semantic_landmarks,He_Ishikawa_Takemiya_2015_collab_nav_unfamiliar_env}. We focus instead on the best conversation strategies for building a \textbf{shared mental model} of the environment.

Building such a model is particularly demanding when the people involved cannot see each other. A driver and a passenger look at the same street, so an expression such as ``turn here'' is easily understood. Over a text channel, the same expression is ambiguous unless both parties have first established where they are and which way they are facing. They have to do so through language alone, by describing what they see, checking that their descriptions match, and repairing misunderstandings when they do not. Time pressure adds a trade-off: every message spent on establishing common ground is time not spent moving, but moving without it risks losing one another. How people resolve this trade-off, and which of their conversational choices pay off, is the focus of this paper.

Specifically, we address the following research questions:

\begin{itemize}
    \item \textbf{RQ1} What characterizes a successful conversation in this setting, for both the guide and the tourist?

    \item \textbf{RQ2} Given the early stage of a conversation, can we predict the outcome of the collaboration from the observable characteristics of the conversation?

\end{itemize}

To answer these questions, we developed GATOR (Guide and Tourist Outdoor Race), a 2-player game in which a guide, who can see the ground truth route, must lead a tourist, who cannot, to a destination within a limited time. Both can roam the environment freely, but neither knows the other's location, and they communicate only through a chat window.

We conducted two rounds of experiments with human participants. In the first, we analyzed the players' conversations to identify what characterizes the successful ones. In the second, we instructed participants to follow the resulting strategies, namely responding promptly, giving descriptive details, and asking for clarification, and observed an increase in their success rate. These insights can inform the development of better assistive AI technologies, as well as vision and language navigation datasets and agents.

Our contributions are as follows:
\begin{itemize}
    \item We developed a 2-player game for collaborative navigation.
    \item We conducted a two-phase study comprising 475 rounds of game play, recording the players' chat messages and their movements on the street graph.
    \item We quantitatively analyzed the collected data to identify the main characteristics of an efficient and successful conversation in a collaborative task.
    \item Based on our analysis, we propose guidelines for conversation strategies that can support the development of new datasets and assistive AI systems. An additional experiment supports the effectiveness of the proposed strategies.
\end{itemize}

\section{Background}

Understanding how humans navigate and converse efficiently can inform the development of more capable AI-based navigation systems.
\subsection{Dialogue and Communication}

In collaborative settings, a team process is defined as the set of interdependent actions through which members transform inputs, such as individual or team characteristics (e.g., personality, skills, or composition), into desired outcomes, such as performance, cohesion, and goal accomplishment \cite{temporal-framework-of-team-processses}. These processes rely heavily on the interactions and coordinated efforts of the team. In this way, they serve as the bridge between individual contributions and collective success.

A critical factor in effective team processes is situation awareness, defined as an individual's dynamic awareness of the ongoing external environment \cite{situation-awareness-theory}. In collaborative contexts, situation awareness extends beyond personal roles to team situation awareness, a collective cognitive process in which members perceive, understand, and anticipate the situational elements required not only for their own responsibilities but also for those of others \cite{enahncing-effectiveness-of-teams-a-reflection-2018}. This broader awareness is essential for smooth coordination and reduces the likelihood of misunderstandings or errors during joint activities.

Communication plays a fundamental role in fostering both individual and team situation awareness. Because anticipating and responding to dynamic environments requires a shared understanding, team members must continuously interact and exchange information \cite{measurement-of-situation-awareness-1995}. Communication allows them to share their perceptions, clarify uncertainties, and align their interpretations of the situation. It thus not only transmits facts but also builds and sustains collective awareness.

Communication also underpins the cognitive and affective processes of a team. On the cognitive side, it facilitates knowledge integration, joint problem solving, and the development of strategies that draw on the diverse expertise of team members. On the affective side, effective communication fosters trust, reduces conflict, and promotes psychological safety, which in turn enhances team cohesion and resilience. Communication is therefore a central driver of team effectiveness, enabling members to coordinate actions, adapt to changing circumstances, and achieve shared goals.

In this study, we analyze human-generated data from a collaborative task to reveal the communication and teamwork strategies that people use in spatial reasoning and navigation. Based on this analysis, we propose strategies that AI agents can use to communicate more effectively with humans.

\subsection{Spatial Cognition and Collaborative Navigation}

Human navigation requires spatial understanding \cite{Montello_Curtin_Bae_Mitchell_2023_collab_nav_overview_help_from_friends}, proper landmark selection \cite{landmark_selection_2012, Zhou_Weibel_Fu_Winter_Huang_2021_indoor_landmarks}, and efficient communication strategies \cite{Buck_McNamara_Bodenheimer_2020_dyadic_nav}. Individual differences and contextual factors affect how people describe and perceive spatial concepts. For instance, the term ``near'' conveys different meanings when describing the distance between two cities and the distance between two buildings \cite{how_far_is_near_2005}.
People tend to use landmarks when describing spatial concepts, but their choice of landmarks is affected by their familiarity with the place and their sense of direction \cite{landmark_selection_2012}.
Navigation strategies also depend on the context \cite{Hlscher2011_cognitive_strategies}. When navigating to a destination themselves, people take shorter and more efficient routes that require more turns. When giving instructions to a person unfamiliar with the city, however, they favor simplicity, using fewer direction changes and relying on major streets and landmarks.
In general, human navigation is highly capable yet context-dependent, balancing perceptual, cognitive, and communicative processes.

Navigating together differs from navigating alone. Buck et al. \cite{Buck_McNamara_Bodenheimer_2020_dyadic_nav} found that pairs acquire better survey knowledge of a shared virtual environment than individuals do. In a road study, Antrobus et al. \cite{Antrobus_Burnett_Krehl_2017_driver_passenger_collab} showed that drivers guided by a passenger made about as many navigation errors as drivers using a navigation system, but gained significantly better landmark and route knowledge. How people collaborate also depends on who they are and which tools they use. Forlizzi et al. \cite{Forlizzi_Barley_Seder_2010_collab_nav} observed that patterns of prompts, maneuvers, and confirmations varied among parents with their teenage children, couples, and unacquainted pairs. Reilly et al. \cite{Reilly_Mackay_Watters_Inkpen_2009_collab_wayfinding} found that the interface of a shared mobile phone influenced the strategies and outcomes of collaborative wayfinding.

In most of these settings, the partners travel together and share the same surroundings. The scenario in which participants move freely without exact knowledge of each other's location remains understudied. It is also more challenging, since the participants need to communicate to ensure that they share a mental model of their surroundings.

The study closest to ours is that of He et al. \cite{He_Ishikawa_Takemiya_2015_collab_nav_unfamiliar_env}, in which a guide and a tourist start from the same location. Guided by a research assistant, they first follow instructions to navigate two different routes and return to their initial location. They then switch routes and guide each other to the end of the route over the phone. The authors found that pairs whose sense of direction differed greatly had more difficulty collaborating and took longer to give directions, and that the choice of landmarks depended on sense of direction. In our study, by contrast, the guide and the tourist share the same trajectory but are unaware of each other's locations, and the navigation takes place virtually. We also focus on a different question: which characteristics of the conversation itself are associated with success.

\subsection{Vision and Language Navigation}

Following natural language instructions in a visual environment has been studied extensively in AI as vision and language navigation (VLN) \cite{gu-etal-2022-vln_survey}. Datasets for this task cover both indoor environments \cite{Anderson2017VisionandLanguageNI-R2R, room_x_room_2020, qi2020reverie, beyond-nav-graph-2020} and outdoor street-level environments \cite{touchdown_chen2020, hermann2020learning_streetnav, schumann2021_map2seq, vasudevan2021talk2nav}. Early agents were trained on these datasets \cite{Fried2018SpeakerFollowerMF}, whereas more recent ones build on large pre-trained language models \cite{Zhou2023NavGPT, schumann2024velma}. In most of this work, communication is one-directional: the agent receives a complete instruction and cannot ask about it.

A smaller body of work considers dialogue. In Talk the Walk \cite{talk_the_walk_2018}, a guide with a map directs a tourist through New York City neighborhoods, and in Vision-and-Dialog Navigation \cite{thomason_vdn_2019}, a navigator can ask an oracle for help inside a building. Our setting differs in what the guide knows. The guide has neither a bird's-eye view of the environment nor any visual knowledge of where the tourist is or what the tourist sees. Instead, the guide has the same egocentric view as the tourist, with the route revealed as a trail through the environment. Neither player can therefore resolve a misunderstanding alone, which makes the conversation central to the task. Understanding how people succeed under these conditions can inform the design of agents that must communicate, and not merely follow instructions.

\section{Methodology}
We collected data using a game with a purpose (GWAP) approach, in which useful data are generated as a side effect of game play \cite{ahn_2008_gwap}. A game suits our research questions because it gives both players a shared goal and a time limit, while leaving them free to decide what to say and when. This section describes the game, the data collection process, and our analysis of the collected data.

\subsection{Collaborative Navigation Task}
We developed a 2-player game whose environment resembles Google Street View. The game has two roles: guide (oracle) and tourist (follower). Each pair of players is assigned a random trajectory, and both players start at the same point, facing the same direction. They have an egocentric view of the environment and can move around freely, but they must collaborate to navigate to the end of the trajectory.

To make the navigation results comparable, we limit each game to 8 minutes and keep the length of all trajectories to 40 nodes. This is possible because the navigable environment is based on a graph of street view panorama images, in which neighboring nodes are roughly 10 to 20 meters apart.

Apart from knowing that they start at the same location and face the same direction, the players have no knowledge of each other's locations. They must coordinate their movements through a chat window, where they can send as many messages as they want, whenever they want. As depicted in Figure \ref{fig:fig1}, the guide can see the ground truth route, whereas the tourist cannot. The guide therefore has to explain their surroundings clearly to ensure that both players are on the same page.

Because the players can move around freely, they may move far apart and lose track of each other completely. To give them another chance, we teleport the guide to the tourist's location and notify both players of this event. The guide then has to explain a new trajectory, which is the shortest path to the last correct node on the ground truth route that the tourist has visited.

The destination is marked by a 3D model of an alligator, which becomes visible when the players reach it and indicates the end of the game.

A round is considered a success if the tourist reaches the node with the alligator before the time is up. Otherwise, it is considered a failure.

\subsection{Data Collection}
We collected a total of 475 rounds of the game. For each round, we recorded the chat messages exchanged by the players and their ground truth pose traces, which include position and rotation information. We also collected demographic information from the participants, each of whom was assigned an ID to preserve anonymity. In the first phase of our experiments (Section \ref{sec:experiment_design}), we collected 420 rounds, of which we discarded 20 due to errors or bugs during data collection. The total of 475 rounds excludes these discarded rounds.

To keep the participants engaged, we scored them based on the time taken to finish the game, the number of teleports per game, and whether they completed the task. A leaderboard displayed the names of the top 5 tourists and the top 5 guides.

\begin{figure*}[t]
  \centering
  \begin{subfigure}[b]{0.48\textwidth}
    \centering
    \includegraphics[width=\linewidth]{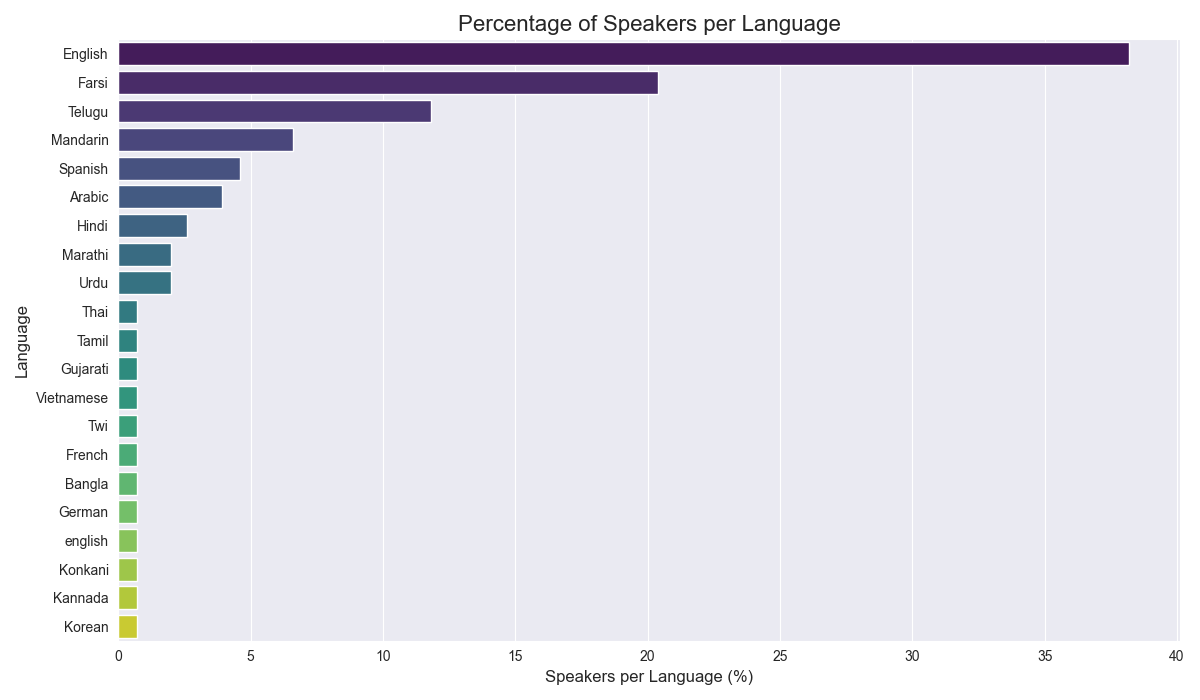}
    \caption{Native language}
    \label{fig:native_lang_hist}
  \end{subfigure}
  \hfill
  \begin{subfigure}[b]{0.48\textwidth}
    \centering
    \includegraphics[width=\linewidth]{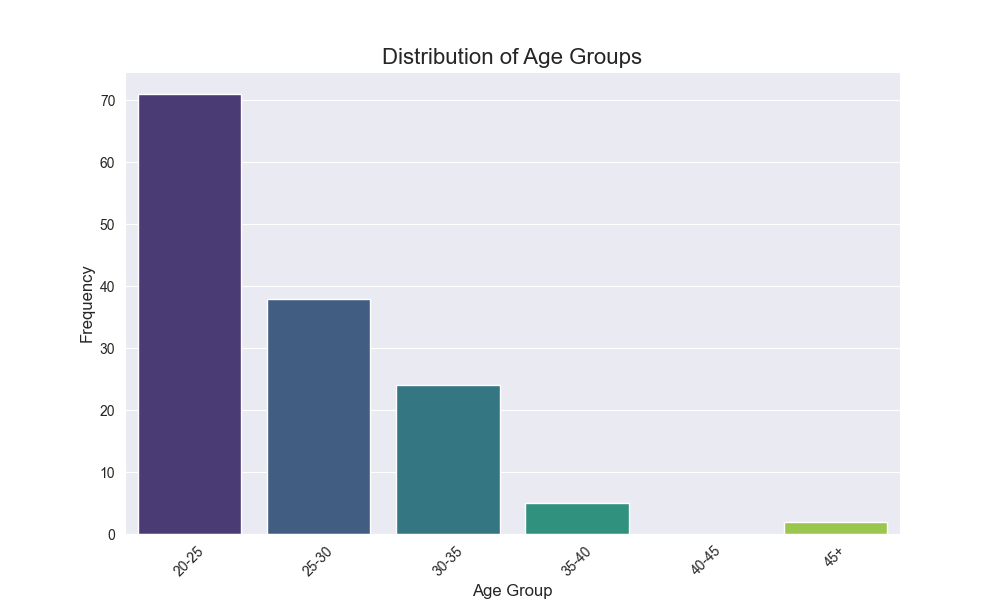}
    \caption{Age}
    \label{fig:age_hist}
  \end{subfigure}
  \caption{Native languages and ages of the participants. Of all participants, 38.2\% were native English speakers.}
  \Description{Two bar charts. The left chart shows the percentage of participants by native language. English is the most common at about 38 percent, followed by Farsi at about 20 percent, Telugu at about 12 percent, Mandarin at about 7 percent, and Spanish at about 5 percent. Arabic, Hindi, Marathi, and Urdu each account for about 2 to 4 percent, and the remaining languages for less than 1 percent each. The right chart shows the number of participants by age group. The counts decrease from about 71 for ages 20 to 25, to 38 for ages 25 to 30, 24 for ages 30 to 35, and 5 for ages 35 to 40. There are none for ages 40 to 45 and about 2 above 45.}
  \label{fig:demographics}
\end{figure*}

A total of 154 participants joined our experiments, of whom 69.5\% identified as male, 27.3\% as female, and 3.2\% as nonbinary.
All conversations were in English. The most common native language among the participants was English (38.2\%), followed by Farsi (20.4\%), Telugu (11.8\%), Mandarin (6.6\%), and Spanish (4.6\%). Figure \ref{fig:native_lang_hist} shows the full list of languages and the corresponding percentages.

The participants included both graduate (55.2\%) and undergraduate (44.8\%) students from a wide range of fields. Most were in engineering and computing fields, such as computer engineering, computer science, electrical engineering, and mechanical engineering. Others were in fields such as biology, anthropology, communication science, and English literature.

The participants were between 17 and 50 years old, with most between 20 and 35 (mean = 25, median = 24, SD = 5.4).
Figure \ref{fig:age_hist} shows a detailed histogram of their ages.

\subsection{Experiment Design}
\label{sec:experiment_design}
We conducted our experiments in two phases.

\textbf{Hypothesis formulation}: In the first phase, we gave the participants general instructions on the game interface and its purpose and had them play. We collected data from 400 rounds and analyzed the patterns and strategies used by players in successful and failed games. Based on this analysis, we formulated hypotheses on the best practices of spatial expression in collaborative navigation. The task completion (success) rate in this phase was 66\%.

\textbf{Hypothesis verification}: In the second phase, we evaluated these hypotheses by instructing the players to implement the strategies that we had formulated. We collected data from 75 rounds. The task completion rate in this phase was 78\%, which supports our hypotheses.

\subsection{Conversation Analysis}
\label{sec:convo_analysis}

Because the players do not know each other's locations, coordinating their movements is challenging. We analyze their conversations both qualitatively and quantitatively to identify the features that distinguish efficient and effective communication styles and strategies.

\subsubsection{Statistical Features}
We use the following features to predict the outcome of a game.

\textbf{Landmarks}: the number of references to landmarks in a message. People tend to refer to surrounding objects and landmarks when conveying geospatial information.

\textbf{Intersections}: the number of references to the word \textit{intersection}. We treat these separately from landmarks because the two serve different purposes. Intersections are decision points, where the players must agree on what action to take next, whereas landmarks help them verify that they are at the same location and facing the same direction.

\textbf{Teleports}: the number of times the guide is teleported to the tourist's location. Since this happens when the players lose track of each other, it indicates how often they become separated and allows us to examine how separation relates to failure.

\textbf{Verbosity}: the length of messages, measured in words. This feature allows us to examine whether talking more helps the players complete the task.

\textbf{Guide--tourist distance} (\textit{dgt}): the distance between the guide and the tourist, measured in nodes on the street graph and averaged over the time window. It indicates how far apart the players have drifted.

\subsubsection{Message types}
To quantify the dynamics of the conversation flow, we annotate each message with one of the following types:
\begin{enumerate}
    \item \textbf{G}reeting (g): the message contains a greeting.
    \item \textbf{D}eclarative (d): the message states the sender's situation or an observation.
    \item \textbf{I}nterrogative (i): the sender asks a question or requests information.
    \item I\textbf{m}perative (m): the sender directs the other player.
    \item \textbf{A}cknowledgment (a): the message confirms or denies a statement made in the previous message.
\end{enumerate}

We then represent each conversation as a bag of bigrams of message types, which captures how the players respond to one another in a turn-taking conversation. In the feature names, \textit{G} and \textit{T} denote the guide and the tourist, and the lowercase letter that follows denotes the message type. For example, \textit{GmTa} denotes an imperative message from the guide followed by an acknowledgment from the tourist. The chat in Figure \ref{fig:fig1} contains such a pair: the guide writes ``Turn left at the intersection'' (\textit{Gm}), and the tourist replies ``OK'' (\textit{Ta}). Bigrams with the same sender, such as \textit{GmGd}, capture cases in which one player sends several messages in a row.

\subsubsection{Feature Effects and Importance}
We use multi-class logistic regression to classify the conversations into four classes based on the outcome of the game. Three classes contain successful games, grouped by how quickly the players completed the task (early, mid, and late finishers), and the fourth contains failed games. Section \ref{sec:early_prediction} gives the time windows that define these classes. We chose logistic regression because our aim is to understand which conversational features matter, not to maximize predictive performance, and a linear model keeps the contribution of each feature easy to interpret.

We then use SHapley Additive exPlanations (SHAP) \cite{shap_2017} to analyze the importance of each feature and its contribution to the prediction of each class.

\section{Findings}
Due to the collaborative nature of the task, the conversation flow takes different shapes and styles as the game progresses. The length of the games also varies, regardless of the quality of the conversations.

\subsection{Early prediction of game's outcome from conversation features}
\label{sec:early_prediction}

\begin{figure}[t]
    \centering
    \includegraphics[width=1.0\linewidth]{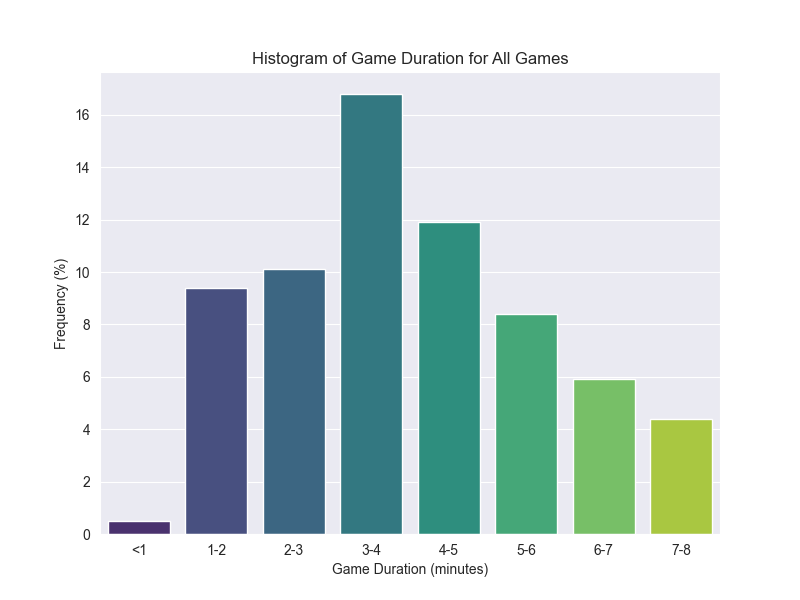}
    \caption{Distribution of game lengths.}
    \Description{Bar chart of the percentage of games by duration in one-minute intervals. The percentage rises from less than 1 percent below 1 minute to about 9 percent at 1 to 2 minutes and 10 percent at 2 to 3 minutes, peaks at about 17 percent at 3 to 4 minutes, and then falls steadily to about 12, 8, 6, and 4 percent for the remaining intervals up to 8 minutes.}
    \label{fig:game_len}
\end{figure}

\begin{figure*}[t]
    \centering
    \includegraphics[width=1.0\linewidth]{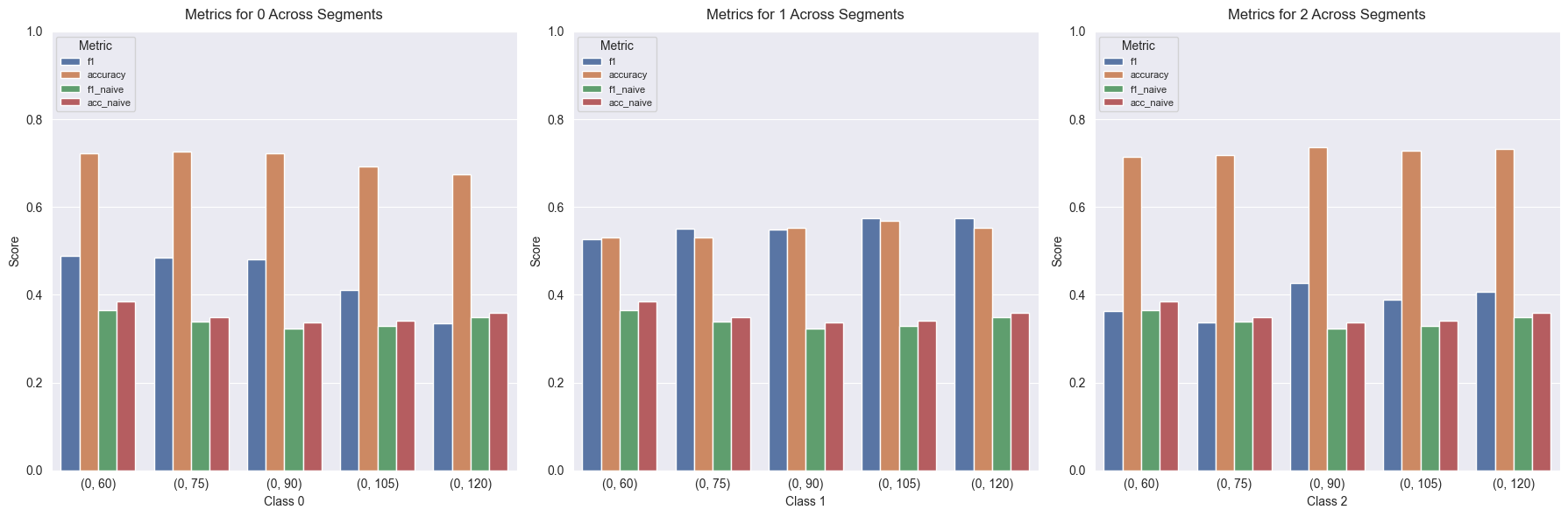}
    \caption{F1 and accuracy scores of predictions based on the initial seconds of the conversation, for early (class 0), mid (class 1), and late finishers (class 2).}
    \Description{Three grouped bar charts, one per class, showing the F1 and accuracy scores of the model and of the naive baseline for input windows covering the first 60, 75, 90, 105, and 120 seconds. The baseline scores stay between about 0.32 and 0.39. For early finishers, model accuracy is about 0.7, and F1 falls from about 0.49 at 60 seconds to 0.34 at 120 seconds. For mid finishers, both model scores are between about 0.53 and 0.58. For late finishers, model accuracy is about 0.73, and F1 is highest at 90 seconds, at about 0.43.}
    \label{fig:f1-acc-time-based-round1}
\end{figure*}

Figure \ref{fig:game_len} shows the distribution of the lengths of successful games in the first phase of the experiment. Based on this distribution, we split the games into four classes:
\begin{enumerate}
    \item Early finishers: succeeded within $[0, 180)$ seconds
    \item Mid finishers: succeeded within $[180, 300)$ seconds
    \item Late finishers: succeeded within $[300, 480)$ seconds
    \item Failures: ran out of time (over 480 seconds)
\end{enumerate}

Successful games most often lasted between 3 and 4 minutes, and longer games became steadily less frequent toward the 8-minute limit. Mid finishers are therefore the largest group of successful games. Distinguishing between these groups allows us to ask not only whether a conversation led to success, but also how efficiently it did so.

We use the features described in Section \ref{sec:convo_analysis} as inputs to a multi-class logistic regression classifier. To make predictions from the early stage of the conversation, we compute the features over a limited time window at the start of the game. Rather than predicting only success or failure, we predict whether a game will succeed within one of the time windows above or fail.

Figure \ref{fig:f1-acc-time-based-round1} shows the F1 and accuracy scores of our model compared to a naive baseline that always predicts the majority class. Ideally, predictions should be made as early as possible. However, the results show that the difference between our model and the naive baseline is largest when the first 90 seconds of the game are used as input. We therefore base our analysis on this window.

At 90 seconds, the model reaches F1 scores of approximately 0.48 for early, 0.55 for mid, and 0.43 for late finishers, compared to 0.32 for the baseline. The classes also differ in how the scores change with the length of the window. For early finishers, the F1 score is highest for the shortest windows and drops to the level of the baseline at 120 seconds. For mid finishers, it increases slightly as more of the conversation is observed. The signals that distinguish the fastest games thus appear at the very beginning of the conversation. While the scores leave considerable room for improvement, they show that the first moments of a conversation already carry information about its outcome.

\subsection{Analysis of feature importance in conversations}

As Figure \ref{fig:f1-acc-time-based-round1} shows, the predictive model outperforms the naive baseline at 90 seconds for \textit{early}, \textit{mid}, and \textit{late finishers}. We therefore examine which features drive its predictions.

\begin{figure*}[t]
    \centering
    \begin{subfigure}[b]{0.48\textwidth}
        \centering
        \includegraphics[width=\linewidth]{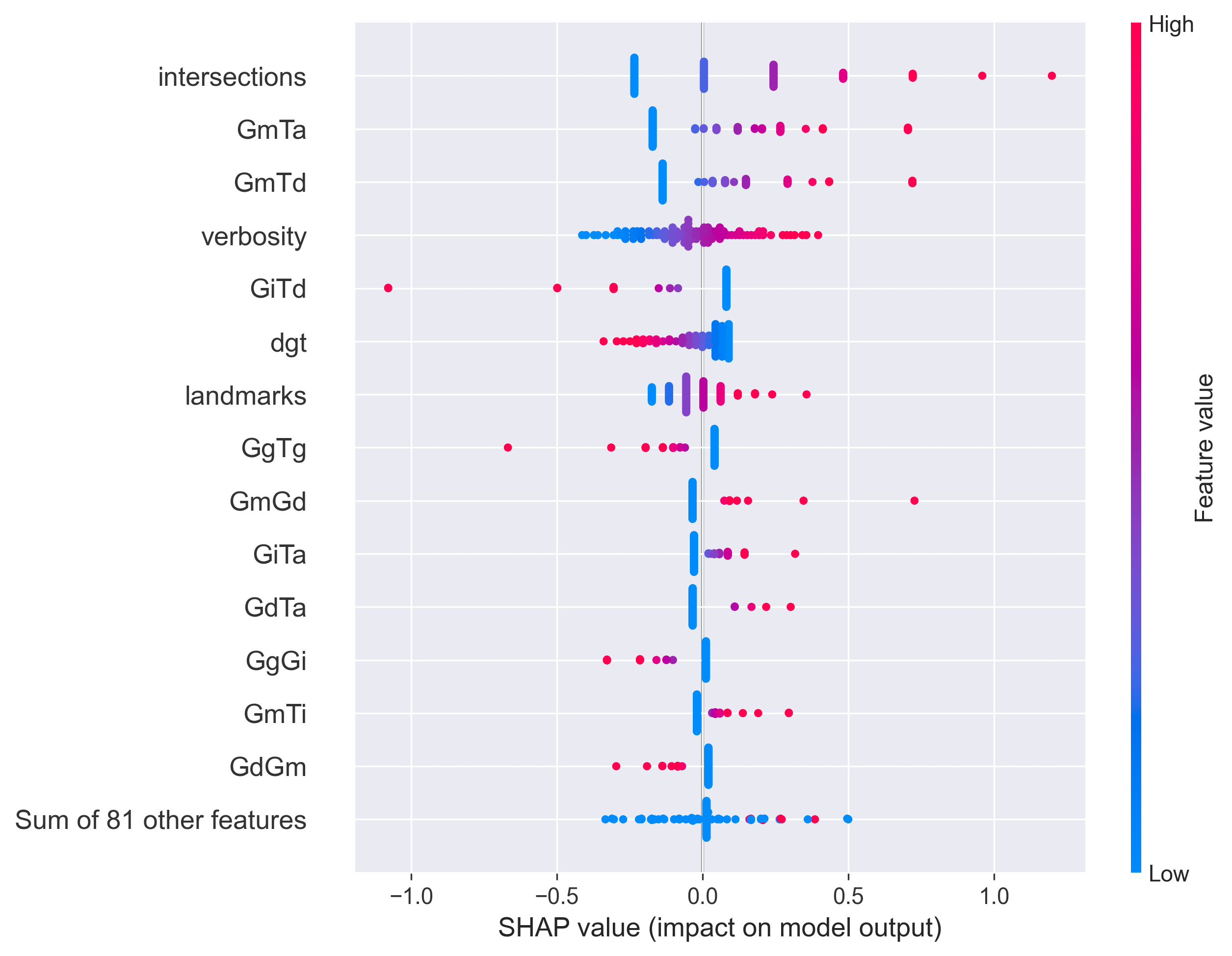}
        \caption{Early finishers}
        \label{fig:shap-class0}
    \end{subfigure}
    \hfill
    \begin{subfigure}[b]{0.48\textwidth}
        \centering
        \includegraphics[width=\linewidth]{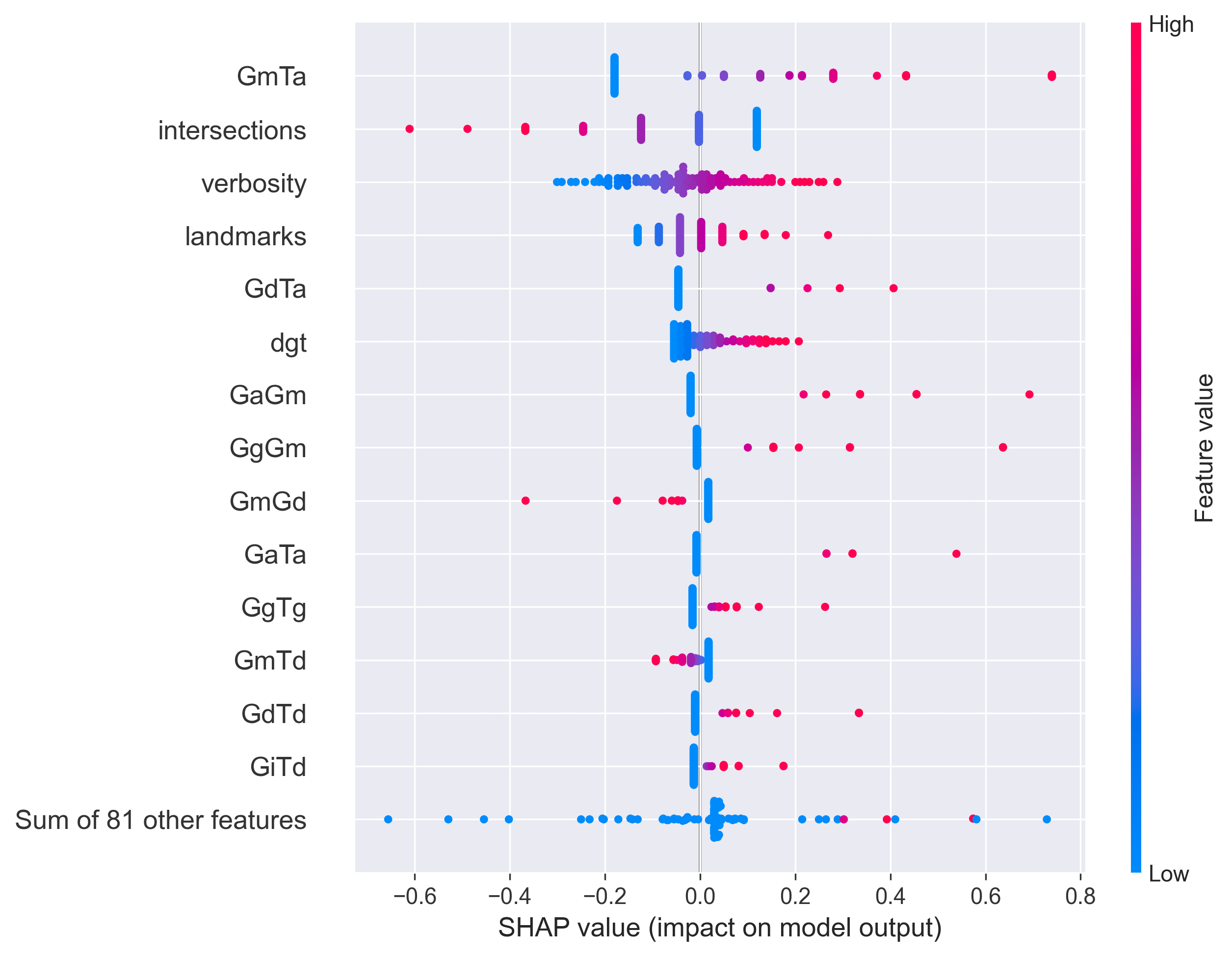}
        \caption{Mid finishers}
        \label{fig:shap-class1}
    \end{subfigure}

    \medskip
    \begin{subfigure}[b]{0.48\textwidth}
        \centering
        \includegraphics[width=\linewidth]{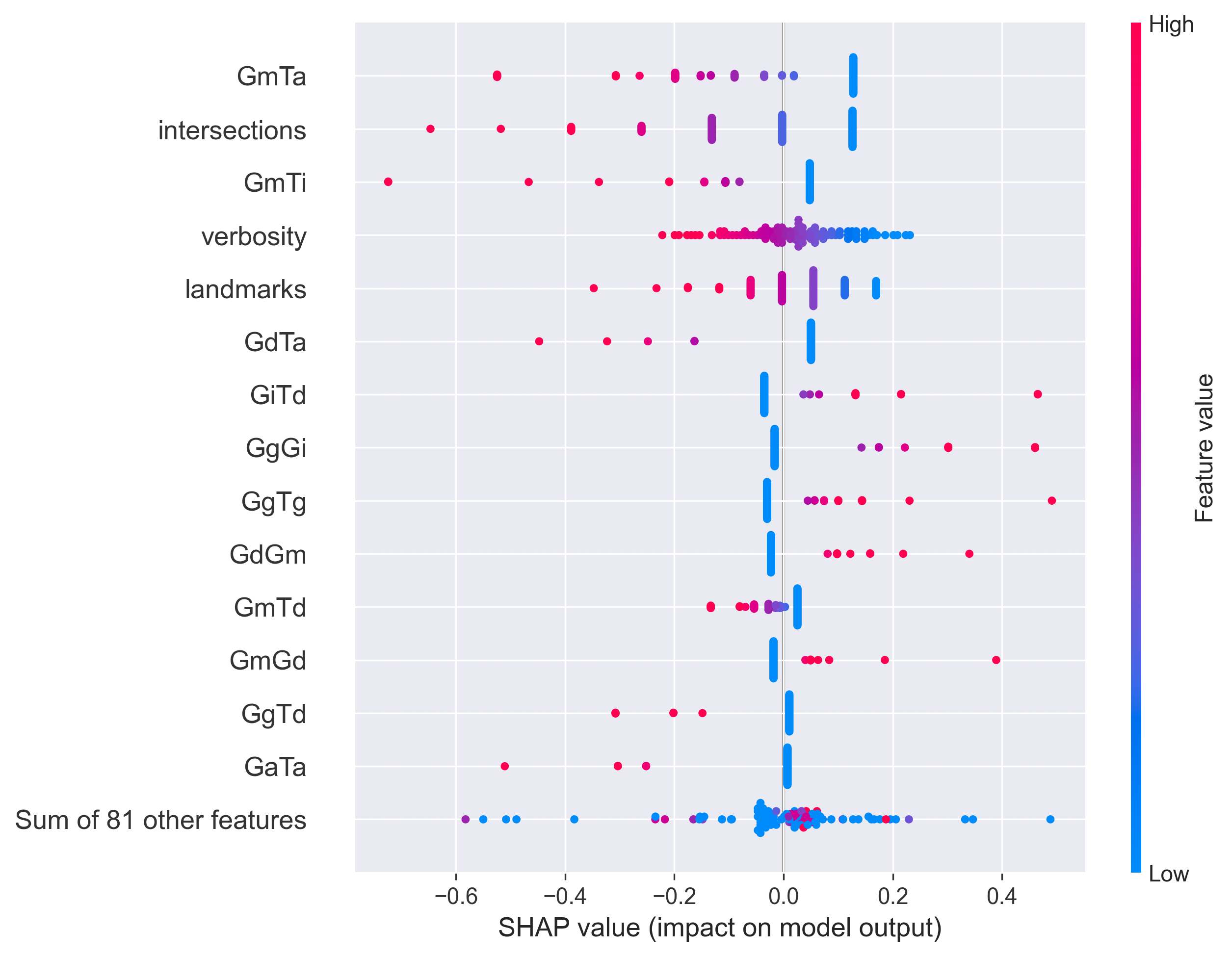}
        \caption{Late finishers}
        \label{fig:shap-class2}
    \end{subfigure}
    \hfill
    \begin{subfigure}[b]{0.48\textwidth}
        \centering
        \includegraphics[width=\linewidth]{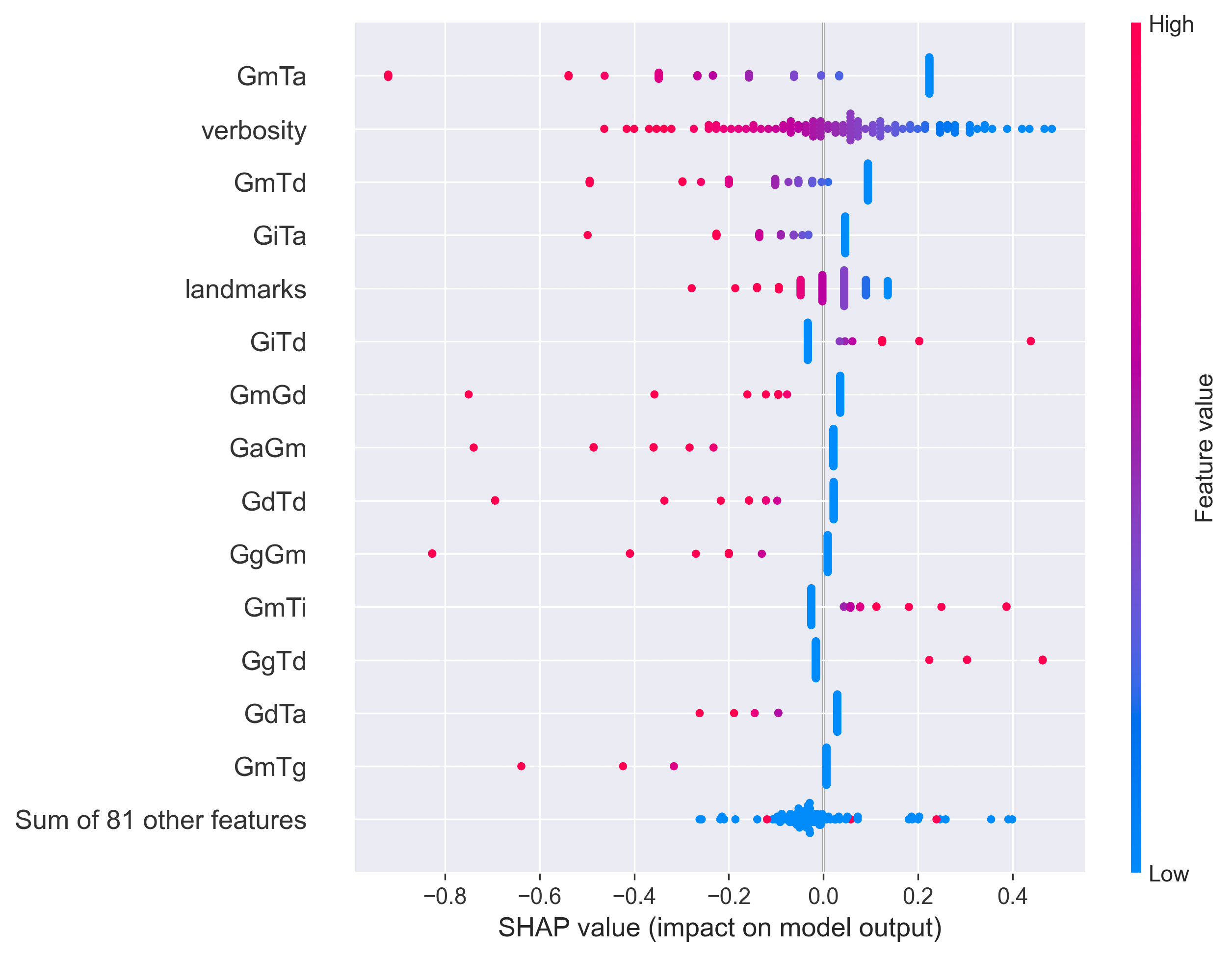}
        \caption{Failures}
        \label{fig:shap-class3}
    \end{subfigure}
    \caption{SHAP values of the conversation features for each class, computed over the first 90 seconds of the game. Each point represents a game, and its color indicates the feature value. Points to the right of zero increase the predicted likelihood of the class.}
    \Description{Four SHAP beeswarm plots, one per class. Each plot lists 14 individual features in order of importance, followed by the sum of the 81 other features. The most important feature is intersections for early finishers, and an instruction from the guide followed by an acknowledgment from the tourist for the other three classes. High values of this instruction and acknowledgment feature lie to the right of zero for early and mid finishers and to the left of zero for late finishers and failures. Verbosity and landmarks show the same pattern. High values of intersections lie to the right of zero for early finishers and to the left of zero for mid and late finishers.}
    \label{fig:shap}
\end{figure*}

Figure \ref{fig:shap} shows the importance of each conversation feature and its contribution to the predicted class, and Table \ref{tab:shap-summary} summarizes the direction of the effects that we discuss below.

\begin{table}[t]
    \caption{Direction of feature effects on the prediction of each class, as read from Figure \ref{fig:shap}. A plus (minus) sign means that higher feature values increase (decrease) the predicted likelihood of the class. Parentheses mark weak effects, and n/s marks features not shown individually for that class.}
    \label{tab:shap-summary}
    \begin{tabular}{lcccc}
        \toprule
        Feature & Early & Mid & Late & Failure \\
        \midrule
        \textit{GmTa} & $+$ & $+$ & $-$ & $-$ \\
        \textit{GmTd} & $+$ & $(-)$ & $(-)$ & $-$ \\
        \textit{GdTa} & $+$ & $+$ & $-$ & $-$ \\
        \textit{GiTa} & $+$ & n/s & n/s & $-$ \\
        \textit{GiTd} & $-$ & $(+)$ & $+$ & $+$ \\
        \textit{GmTi} & $(+)$ & n/s & $-$ & $+$ \\
        \textit{GgTg} & $-$ & $(+)$ & $+$ & n/s \\
        Landmarks & $+$ & $+$ & $-$ & $-$ \\
        Verbosity & $+$ & $+$ & $-$ & $-$ \\
        Intersections & $+$ & $-$ & $-$ & n/s \\
        \textit{dgt} & $-$ & $+$ & n/s & n/s \\
        \bottomrule
    \end{tabular}
\end{table}

\textbf{Instruction Following}: When the tourist acknowledges the guide's instructions (\textit{GmTa}), early and mid finishes become more likely, and late finishes and failures less likely. Responding to an instruction with a description of one's state or surroundings (\textit{GmTd}) is more specific to early finishers. Tourists in faster games were thus more likely to acknowledge instructions, and in the fastest games also to describe their situation. The benefit of acknowledgments is not limited to instructions. Acknowledging a description (\textit{GdTa}) follows the same pattern as \textit{GmTa}, and acknowledging a question (\textit{GiTa}) makes early finishes more likely and failures less likely. Acknowledgments are short, but they tell the guide that a message was received and that it is safe to continue. Without them, the guide has to guess whether the tourist is following. Our qualitative analysis of the messages also showed that this pattern reflects a proactive conversation in which the participants respond to one another promptly. 

\textbf{Confusion and Synchronization of Shared Knowledge}: Exchanges of questions and answers have a mixed relationship with the outcome. Exchanges in which the guide asks a question and the tourist describes their state or surroundings (\textit{GiTd}) make early finishes less likely, and late finishes and failures more likely. This may indicate that the players had lost track of each other's situations and needed to re-synchronize their shared knowledge. Responding to an instruction with a question (\textit{GmTi}) makes failures and, to a smaller extent, early finishes more likely. Thus, a question from the tourist early in the game is not by itself a sign of failure: it may reflect confusion, but also a timely request for clarification. In contrast, when the tourist and the guide did not actively engage in the conversation, we did not observe \textit{requests for clarification} from the tourist. Instead, both players sent multiple messages of different types while mostly disregarding each other's messages.

\textbf{Informative Communication}: More references to \textit{landmarks} and higher \textit{verbosity} (the number of words per message) are associated with early and mid finishes. References to the word \textit{intersection}, a key decision point in the game, are the most important feature for early finishers, but make mid and late finishes less likely. A possible explanation is that players in faster games conveyed more information early in the conversation, which allowed them to complete the task sooner. Landmarks and intersections play complementary roles here: a landmark helps the players confirm that they are at the same place, and an intersection tells them where the next decision has to be made.

\textbf{Opening Exchanges}: How the players use the first moments of the game also matters. Exchanging greetings (\textit{GgTg}) makes early finishes less likely and late finishes more likely. We do not take this to mean that greetings are harmful. In a game limited to 8 minutes, a longer social opening delays the first exchange of spatial information, and it may also reflect a more relaxed pace of play.

\textbf{Guide--Tourist Distance}: Greater distance (\textit{dgt}) in the first 90 seconds makes early finishes less likely and mid finishes more likely, suggesting that the fastest pairs stayed closer together from the start. %

\subsection{Conversation Strategies: Formulation}
Based on the feature analysis above, we hypothesize that the following strategies are effective in a collaborative navigation task:
\begin{enumerate}
    \item \textbf{Engage in the conversation proactively and respond as early as possible.} This strategy is motivated by the positive contribution of acknowledgments to faster success, and by our qualitative observation that participants in proactive conversations respond to one another promptly.
    \item \textbf{Describe your location, status, and surroundings in as much detail as possible.} This strategy follows from the contributions of landmarks, verbosity, and, for the fastest games, intersections and descriptive responses to instructions (\textit{GmTd}).
    \item \textbf{Do not make assumptions; ask for clarification instead.} This strategy is motivated mainly by our qualitative analysis, in which players who did not engage with each other sent messages without requesting clarification. The feature analysis is less conclusive, since questions from the tourist are associated with both early finishes and failures.
\end{enumerate}

\subsection{Conversation Strategies: Evaluation}
In the second phase of the experiment, we instructed the participants to follow our conversation strategies. Their success rate was $78\%$, compared to $66\%$ in the first phase, an increase of 12 percentage points. The strategies are simple enough to be conveyed as brief instructions before the game, and they require no change to the interface or the task. These results support our hypotheses.

\section{Discussion}
Our GWAP approach allowed us to investigate the characteristics of conversations in a navigation scenario in which people race against time to complete a task collaboratively.

\subsection{RQ1: Characteristics of successful conversations}
Our results point to three key characteristics of successful collaborative navigation.

\textit{Descriptive language} reduces ambiguity by conveying as much detail as possible about each participant's location and situation, including landmarks \cite{landmark_selection_2012}, directions, and spatial descriptions. This finding aligns with the observations of Ziegler et al. \cite{Ziegler2011_route_inst_details}, who underscore the use of landmarks and detailed descriptions as a key factor in navigation, particularly in unfamiliar environments. Their experiments, however, were conducted in an instruction-following setting.

\textit{Proactive engagement} in the conversation allows the participants to build shared mental models \cite{shared-mental-model-and-communication-2022} and develop team situation awareness \cite{Zhang2023_communination_strategies}. In our setting, the players have no other source of information about their partner. A missing reply is therefore ambiguous: the partner may be moving, confused, or lost. Prompt replies, even brief ones, remove this ambiguity and let the players correct errors before they drift apart.

\textit{Requests for clarification} are another aspect of successful collaboration, and one that was missing in failure cases. This is particularly notable because participants tend to make assumptions about each other's locations and directions, which leads to misalignment in their shared mental model of the task and environment \cite{shared-mental-model-and-communication-2022}.

\subsection{RQ2: Prediction of the outcome}
Our findings suggest that the outcome of the navigation task can be predicted from the limited data available in the early moments of a conversation. This has two implications. First, it allows us to analyze conversations through the lens of their characteristics. Second, it suggests that conversations in human-agent teaming (HAT) can be guided toward greater efficiency \cite{shared-mental-model-and-communication-2022}. For example, a system that monitors the first 90 seconds of a conversation could prompt the players to describe their surroundings or to confirm an instruction when the conversation shows signs of a slow or failing game.

\subsection{Implications for AI agents}
Our findings suggest several considerations for agents that navigate together with people, whether in the role of the guide or the tourist.

\textit{Acknowledge, then act.} Agents that follow instructions are usually judged by whether they reach the goal. Our results suggest that they should also signal that an instruction was understood and report what they see as they carry it out. This is in line with Zhang et al. \cite{Zhang2023_communination_strategies}, who found that proactive communication by AI teammates can facilitate human trust and situation awareness.

\textit{Ground instructions in what the partner can verify.} An agent acting as a guide should refer to landmarks and intersections rather than rely on directions alone, so that its partner can confirm being at the right place before making a decision.

\textit{Treat uncertainty as a reason to communicate.} When an instruction does not match what an agent observes, the agent should ask instead of choosing the most likely interpretation. Most VLN datasets do not support this behavior, because their instructions are fixed in advance. Collecting two-way conversations in which neither party has complete information would help to train and evaluate it.

These considerations are derived from conversations between people. Schelble et al. \cite{shared-mental-model-and-communication-2022} found that human-agent teams resemble human-only teams in the importance of communication for developing team cognition, but also differ from them in that they benefit from action-related communication and explicitly shared goals. Whether our strategies transfer to human-agent teams therefore remains to be tested.

\section{Conclusion, Limitations, and Future Work}

In this paper, we explored how people express spatial concepts in a collaborative navigation task, using a game with a purpose (GWAP) approach. We developed a 2-player game with an environment resembling Google Street View, in which pairs of players are assigned a random route in Manhattan, NY, and must navigate to the destination within a limited time.

By analyzing 400 rounds of the game, we found that players in the most successful conversations respond promptly, use descriptive language, and ask for clarification. In a second phase comprising 75 rounds, players who were instructed to follow these strategies achieved a higher success rate, which supports our findings. Our findings shed light on the strategies needed when creating AI agents for vision and language navigation tasks. They can also guide better data collection strategies for future experiments.

Our study has several limitations, which suggest directions for future work. First, it covers an area of Manhattan, NY, whose grid-based structure makes routing less challenging. This may reduce the diversity of the conversations, favoring directional commands over more descriptive instructions. Second, we considered only conversations in English. The way people describe spatial and navigational concepts tends to differ between languages, especially those from different language families, so our findings on efficient conversations are limited to English. Third, we used text as the communication medium. Other media, such as voice, could convey more information, including feelings (e.g., frustration or excitement) and signals of the thought process (e.g., pauses in the middle of a conversation). Fourth, our participants all had a higher education background. A more diverse cohort could reveal more about efficient conversations. Fifth, our feature analysis identifies associations, not causes. For example, players who are already on the right track may find it easier to acknowledge instructions. Sixth, the second phase followed the first, and all of its players received all three strategies. We therefore cannot separate the effects of the individual strategies or rule out other differences between the two phases. A controlled experiment that assigns players to different strategies at random would address this limitation.

Beyond addressing these limitations, a promising direction is to use the insights from our data to develop AI agents, compare them with baselines, and explore how our proposed guidelines affect their efficiency in similar tasks.

\bibliographystyle{ACM-Reference-Format}
\bibliography{refs}

\end{document}